\documentclass[letterpaper]{article} %
\usepackage[ccby]{aaai2027}  %
\usepackage[hyphens]{url}  %
\usepackage{graphicx} %
\usepackage{natbib}  %
\usepackage{caption} %
\usepackage{amsmath,amssymb}
\usepackage{multirow}
\usepackage{makecell}
\usepackage{booktabs}
\usepackage{pifont}
\usepackage{xcolor}
\usepackage{colortbl}
\title{DRF: Deterministic Residual Flow for Few-Step Pansharpening}
\author{
    Shiqi Cao\textsuperscript{\rm 1},
    Shangqi Deng\textsuperscript{\rm 2},
    Liang-Jian Deng\textsuperscript{\rm 1}\corresponding
}
\affiliations{
    \textsuperscript{\rm 1}University of Electronic Science and Technology of China, Chengdu, Sichuan, China\\
    \textsuperscript{\rm 2}Xi'an Jiaotong University, Xi'an, Shaanxi, China\\
    72611125@cityu-dg.edu.cn,
    shangqideng@stu.xjtu.edu.cn,
    liangjian.deng@uestc.edu.cn
}

\begin{document}

\maketitle

\begin{abstract}
Diffusion models deliver impressive pansharpening quality but remain limited by long stochastic sampling, and
existing accelerators (DDIM-style solvers, residual-shifting schemes) degrade sharply once the step budget becomes
small. Because pansharpening is strongly constrained by the PAN geometry with a near-unique solution, it need not explore a
multimodal image manifold or inherit the step cost of unconstrained generation. We
propose the Deterministic Residual Flow (DRF), a single-stage framework that decouples what to transport from how to
transport it. In image space, transport reduces to a single deterministic addition of the global residual field. In residual space, rather
than regressing this field directly (which converges to a blurry mean under sensor noise and misregistration), we estimate it with a lightweight stochastic diffusion prior acting as a frequency-aware regularizer. Because the task is strongly constrained by the PAN geometry, the prior needs little exploration: a \emph{single} sampling step suffices, with no multi-stage reflow or distillation. We trace this efficiency to a geometric property we measure directly: the anchored residual transport follows an almost perfectly straight path (per-step turning angle ${\sim}0.02^\circ$, path-to-chord ratio $1.00$), and a paired comparison on 20 WorldView-3 scenes shows that reducing
the sampling budget from 500 steps to one changes mean SAM from $2.7180$ to $2.7183$ (mean paired increase $3.3\times10^{-4}$, Wilcoxon signed-rank test $p<0.001$). The resulting single-step pipeline ($\mathrm{NFE}=1$) runs in ${\sim}0.07$\,s. Across WorldView-3, GaoFen-2, and QuickBird, DRF sets new state-of-the-art reduced-resolution fidelity and stays competitive at full resolution in one network evaluation, outperforming one-step OTFM.
\end{abstract}

\begin{links}
    \link{Code}{https://github.com/KonmaKanSinPack/DRF-Pansharpening}
\end{links}

\section{Introduction}
\label{sec:intro}

\begin{figure}[!t]
    \centering
    \includegraphics[width=1.0\linewidth]{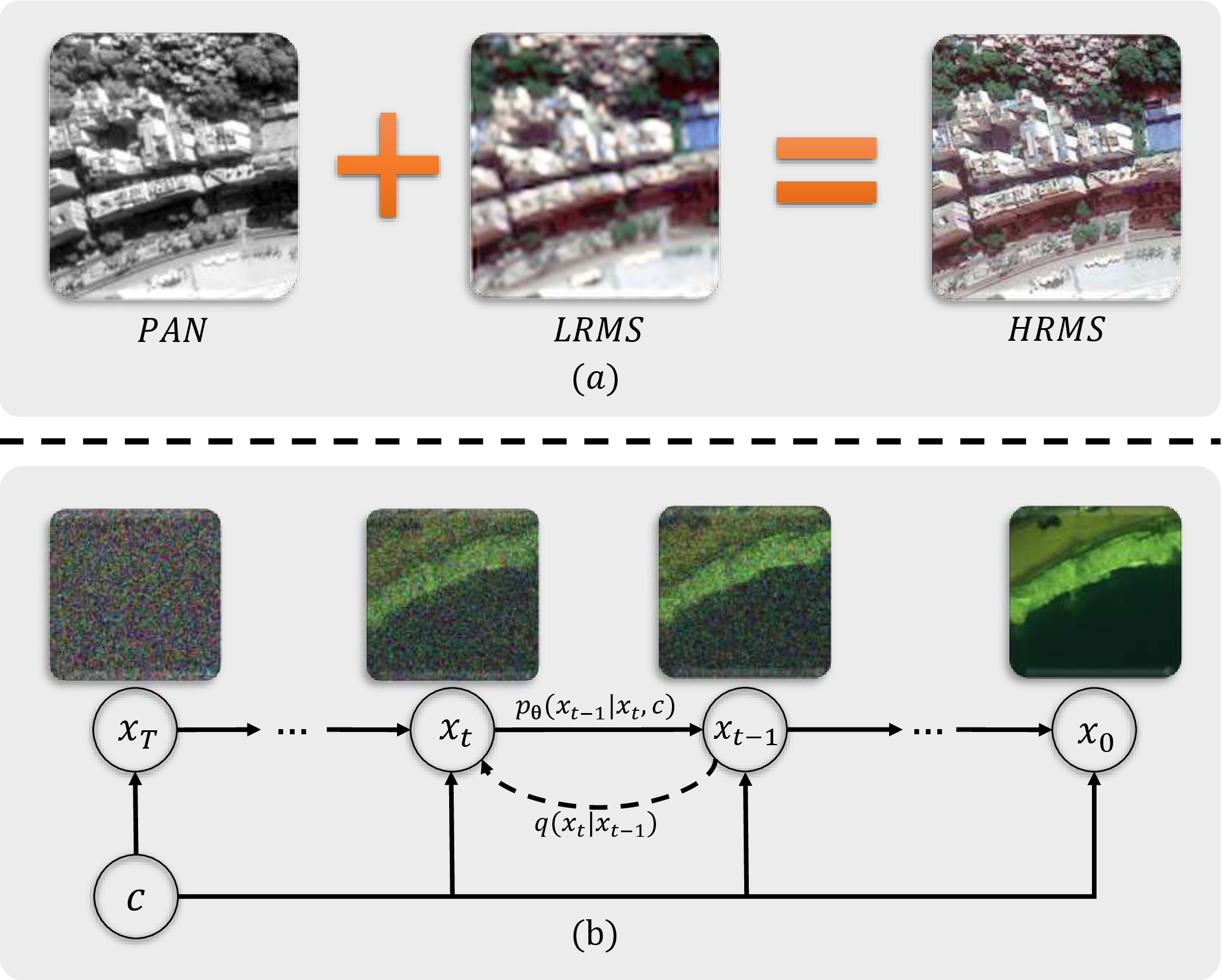}
    \caption{(a) Pansharpening involves fusing the PAN and LRMS images into an HRMS image. (b) The process of current denoising diffusion model utilized in pansharpening. The $q(x_t|x_{t-1})$, $p_\theta(x_{t-1}|x_t,c)$, and $c$ represent the noise-adding forward process, the denoising backward process, and the condition, respectively.}
    \label{fig: introduce of pansharpening}
\end{figure}

Pansharpening, a fundamental problem in multi-source image fusion (MSIF), fuses a low-resolution multi-spectral image (LRMS) with a high-resolution panchromatic image (PAN) to produce a high-resolution multi-spectral image (HRMS, Fig.~\ref{fig: introduce of pansharpening}). Existing methods fall into four categories: (1) component substitution (CS)~\cite{kwarteng1989extracting, laben2000process, aiazzi2007improving, qu2017hyperspectral}, (2) multiresolution analysis (MRA)~\cite{otazu2005introduction, liu2000smoothing, aiazzi2006mtf, vivone2013contrast}, (3) variational optimization (VO)~\cite{he2014new, moeller2009variational, wang2018high, wu2023lrtcfpan}, and (4) deep learning (DL)~\cite{pnn, yang2017pannet, deng2020detail, 10504844}, the last being most related to our work.

Deep learning, especially Convolutional Neural Networks (CNNs)~\cite{resnet, unet}, has driven major progress in pansharpening, from PNN~\cite{pnn} to PanNet~\cite{yang2017pannet} and TFNet~\cite{ResTFNet}, though vanilla convolutions can oversmooth spatial boundaries.

Diffusion models have demonstrated remarkable success across domains including conditional generation~\cite{ho2020denoising}, image translation~\cite{saharia2022palette}, and pansharpening~\cite{10136205} (Fig.~\ref{fig: introduce of pansharpening}), attributed to their structured Markov chain formulation. Unlike GANs, they ensure stable training by progressively perturbing data to predefined priors (forward process) and reconstructing through iterative denoising (reverse process). However, existing acceleration techniques~\cite{ddim,dpm_solver} often degrade performance and inadequately utilize LRMS/PAN data in pansharpening due to noise-initiated reverse sampling.

Unlike unconstrained generation, pansharpening is tightly constrained by the PAN geometry, so the LRMS-to-HRMS transport follows a near-straight path (Fig.~\ref{fig: straightness}) and requires only a single integration step rather than hundreds. DRF exploits this property by decoupling \emph{what} to transport (the residual field, estimated by a lightweight diffusion prior that avoids the blurry-mean failure of direct regression) from \emph{how} to transport it (a single deterministic addition), requiring no multi-stage reflow or distillation.
To sum up, the main contributions of this work are as follows:
\begin{enumerate}
    \item We formulate an anchored residual diffusion framework for pansharpening, where the reverse process starts from the LRMS-anchored residual rather than pure noise, building on ResShift~\cite{yue2024resshift}, DDIF~\cite{cao2024diffusion}, and degraded-image-anchored bridges~\cite{hou2026ebridge}. In this PAN-constrained setting, image-space transport reduces to a single deterministic addition $I_H = I_L + e_0$, confining diffusion modeling to a lightweight residual prior without reflow or distillation.

    \item We provide a direct, parametrization-free geometric analysis of the transport trajectory, showing that the anchored residual path is nearly straight due to the anchored prior, and verifying empirically that one-step inference ($\mathrm{NFE}=1$) preserves 500-step WV3 fidelity with negligible SAM degradation (see Discussion).

    \item Extensive experiments on WorldView-3, GaoFen-2, and QuickBird show
    that DRF sets new reduced-resolution SOTA, surpassing one-step OTFM and
    recent 2024--25 baselines. On WorldView-3, single-step inference
    ($\mathrm{NFE}=1$) takes approximately $0.07\,\mathrm{s}$ per image.
\end{enumerate}

\section{Related Work}
\label{sec:related}
\subsection{Diffusion Models for Pansharpening}
Unlike generic image generation or super-resolution, pansharpening fuses both LRMS and PAN inputs into HRMS. PanDiff~\cite{10136205} conditions a diffusion model on LRMS and PAN to predict HRMS, while DDIF~\cite{cao2024diffusion} introduces two disentangled modulation modules for domain-specific style and frequency features. However, both require many reverse steps and suffer lengthy sampling; although DDIF adapts the DDIM ODE sampler~\cite{ddim} for speedup, step truncation still degrades fidelity.

\subsection{Accelerating Diffusion Sampling}
Several methods accelerate diffusion sampling. DDIM~\cite{ddim} generalizes DDPM~\cite{ho2020denoising} to non-Markovian generative processes with the same training objective, enabling much faster sampling. ResShift~\cite{yue2024resshift} replaces Gaussian-noise initialization with iterative residual shifting between the low-resolution input and the high-resolution target, substantially reducing the required sampling steps.

Beyond step-truncation, a parallel line of work compresses diffusion into one or a few steps. \emph{Training-based} one-step models, including Consistency Models~\cite{song2023consistency}, Shortcut Models~\cite{frans2025shortcut}, and MeanFlow~\cite{geng2025meanflow}, learn a direct noise-to-data map for \emph{unconstrained} generation using self-consistency, step-size conditioning, or average-velocity objectives. \emph{Distillation-based} methods instead compress a multi-step teacher: InstaFlow~\cite{liu2024instaflow} reflows then distills Stable Diffusion; in restoration, SinSR~\cite{wang2024sinsr} distills ResShift, OSEDiff~\cite{wu2024osediff} applies variational score distillation on a Stable-Diffusion base, FluxSR~\cite{fluxsr2025} distills a FLUX.1 flow-matching model, and FlowSR-style methods~\cite{flowsr2025} couple rectified flow with consistency learning. Most related to us, OTFM~\cite{cao2025otfm} casts pansharpening itself as flow matching and derives an unbalanced-optimal-transport (UOT) dual to enable one-step sampling.

\section{Methods}
\label{sec:method}
\setcounter{equation}{0}
\newcommand{\bsy}[1]{\boldsymbol{#1}}
We assume that HRMS ($x_0$) and LRMS ($x_T$) share the same spatial resolution. If necessary, they can be easily achieved by pre-upsampling the low-resolution image $x_T$ using nearest neighbor interpolation. For convenience, HRMS, LRMS, PAN will be represented by $I_H$, $I_L$, $y$, respectively.

\subsection{Why a Deterministic Residual Flow?}
According to DPM-Solver~\cite{dpm_solver}, the diffusion process can be formulated as SDEs/ODEs.
To speed up this process, Rectified Flow~\cite{liu2022flow} shows that the transport from $x_T$ to $x_0$ should follow straight lines as much as possible, since this makes the Euler simulation more precise at every $t$.

To create a straight line, Rectified Flow defines the linear interpolation $X_t = tX_1 + (1-t)X_0$ and integrates $\frac{d}{dt}X_t = v(X_t,t)$ by the Euler method. However, for an unconstrained coupling the interpolation paths intersect, making the ODE solution at a crossing non-unique.

To resolve this, RF~\cite{liu2022flow} trains two stages: a 1-Rectified Flow that removes crossings by minimizing
\begin{equation}
    \operatorname*{min}_{v} \int_{0}^{1} \mathbb{E}_{X_{0}, X_{1}} \left[ \| ( X_{1}-X_{0} )-v ( X_{t}, t ) \|^{2} \right] dt,
    \label{eq: flow_1}
\end{equation}
\label{sec: rf}
with $X_{t}=t X_{1}+( 1-t ) X_{0}$, ${X_{0} \sim\pi_{0}, X_{1} \sim\pi_{1}}$, followed by a 2-Rectified Flow that straightens the trajectories.

\begin{figure}[t]
    \centering
    \includegraphics[width=\columnwidth]{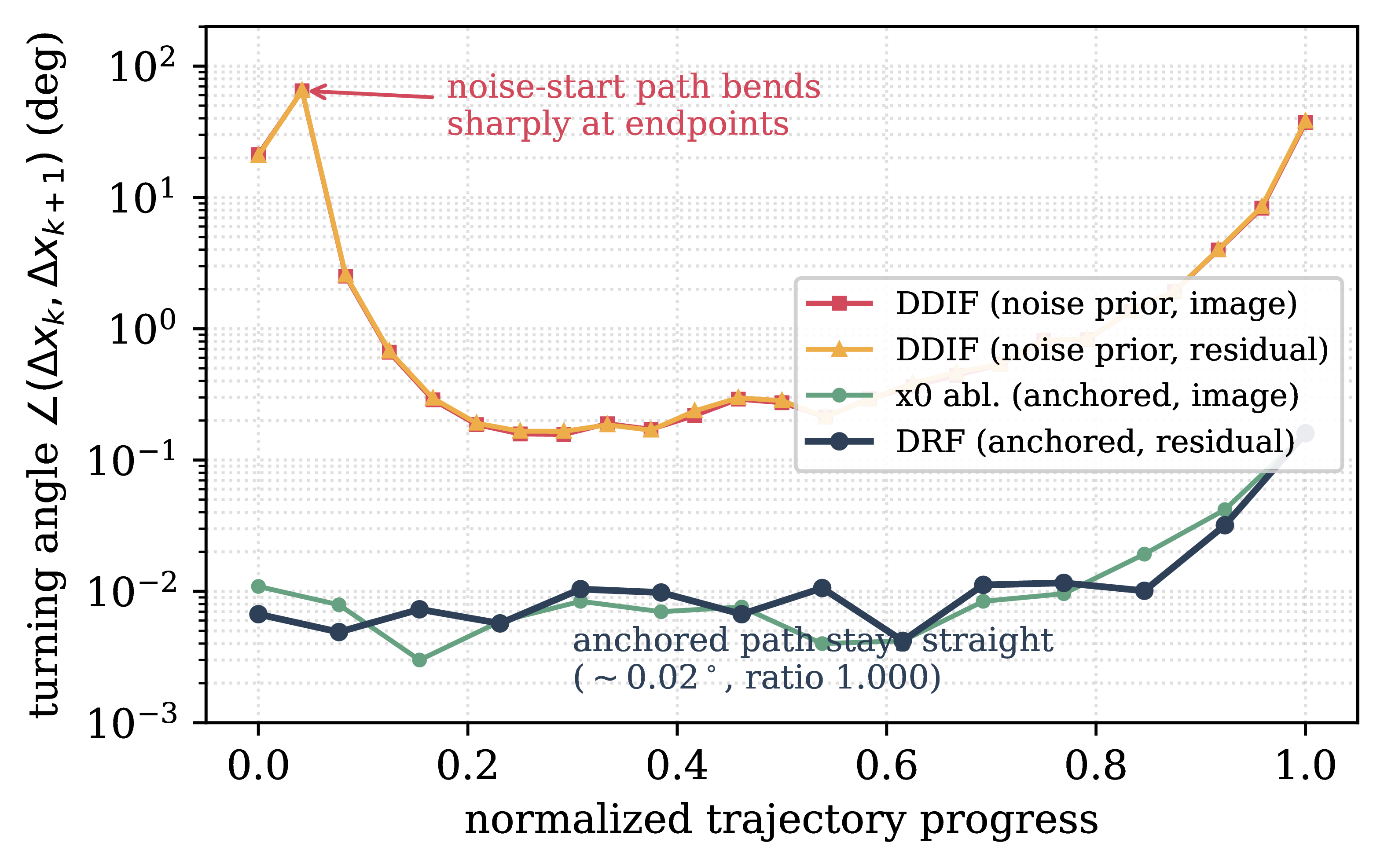}
    \caption{Per-step turning angle along the deterministic transport
    trajectory (WV3, log scale). The anchored DRF path stays straight
    (${\sim}0.02^\circ$); the noise-initialized DDIF path turns sharply near both
    endpoints, where large Euler steps fail. Switching the target barely changes
    the geometry, confirming straightness is set by the anchored prior.}
    \label{fig: straightness}
\end{figure}

In pansharpening $X_0\!=\!I_L$ and $X_1\!=\!I_H$ are fixed pairs (here the RF index is reversed from the diffusion one, where $x_0\!=\!I_H$), so the transport from $I_L$ to $I_H$ is nearly straight with minimal crossing (quantified later, Fig.~\ref{fig: straightness}, path-to-chord ratio $1.00$); the second reflow stage of RF is thus unnecessary. Since $X_1-X_0$ in Eq.~\eqref{eq: flow_1} is exactly the residual $e_0$, the target velocity is the residual itself, and with a straight path the image-space ODE integrates in a single step: $I_H = I_L + e_0$.

\begin{figure}[t]
    \centering
    \includegraphics[width=0.92\columnwidth]{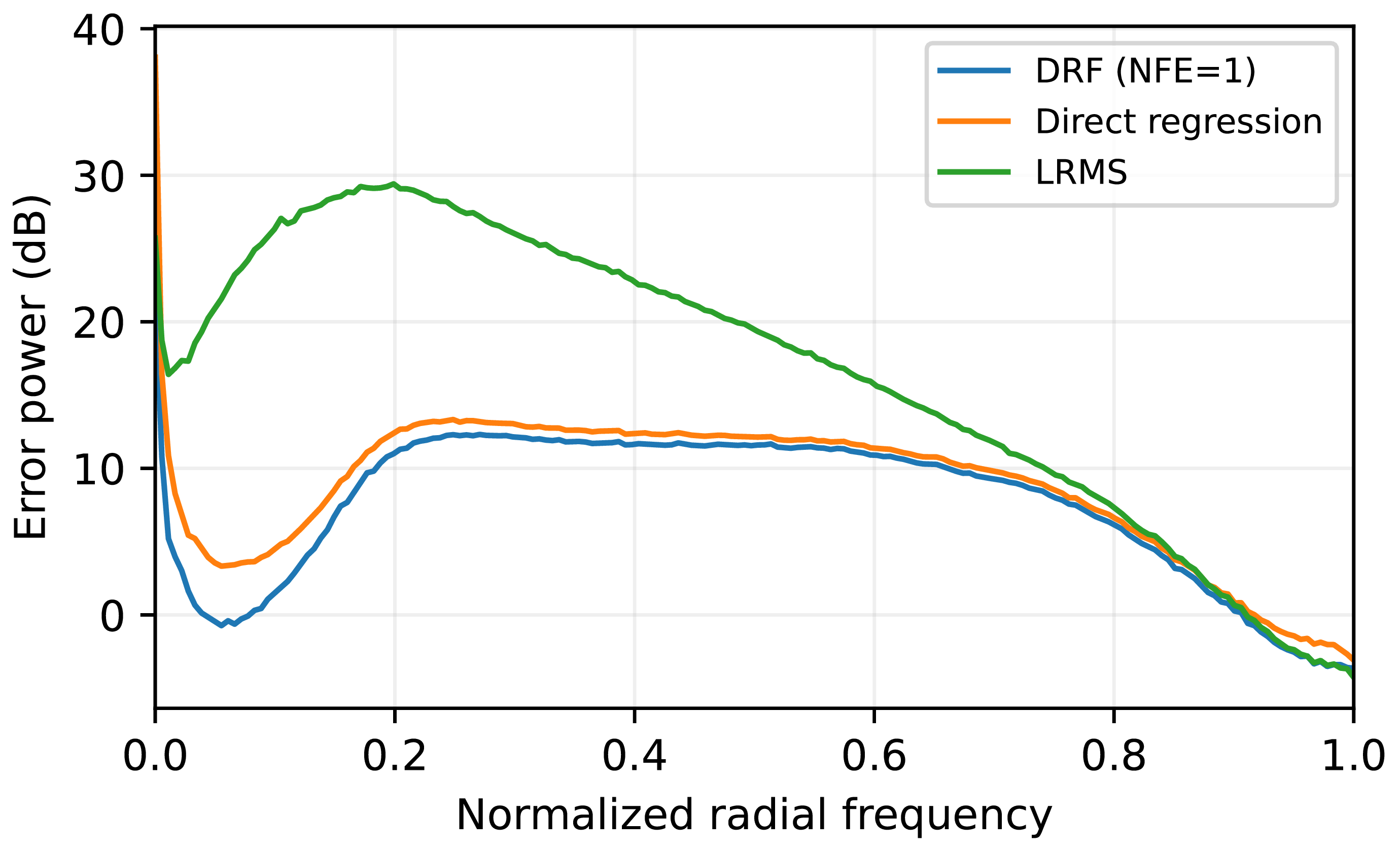}
    \caption{Radial power spectrum of WV3 reconstruction error (images in $[0,1]$). Unnormalized 2D FFT squared magnitudes of prediction minus GT are averaged per radial bin across 20 scenes and 8 bands to obtain $P$, plotted as $10\log_{10}(P+10^{-12})$ against normalized radius. DRF uses $\mathrm{NFE}=1$; lower is better.}
    \label{fig: fourier}
\end{figure}

This decouples the problem into two spaces. \textbf{In the image space}, transport is a single deterministic addition. \textbf{In the residual space}, directly regressing $e_0$ collapses to a blurry mean under sensor noise and misregistration; we therefore estimate $e_0$ with a stochastic diffusion prior acting as a frequency-aware regularizer, so \emph{what} to transport ($e_0$) is estimated by a robust prior while \emph{how} to transport it is a single deterministic step. Two experiments confirm this design. \emph{(i)} A standard Rectified-Flow baseline under the same backbone (single-stage, no reflow; velocity $v\!\approx\!I_H-I_L$, Euler-integrated) converges to only SAM $3.82$/ERGAS $2.76$, far behind our residual diffusion ($2.72$/$2.00$), showing the residual \emph{diffusion} prior drives fidelity; RF degrades only marginally from $25$ to $2$ steps ($3.82\!\rightarrow\!3.90$).
\emph{(ii)} With the same backbone, deterministic direct regression
gives SAM $2.97$ and ERGAS $2.19$, compared with $2.72$ and $2.00$
for DRF. Figure~\ref{fig: fourier} shows that one-step DRF has lower
reconstruction-error power than direct regression. Averaged over radial
bins, the differences (direct regression minus DRF) are $3.33$, $0.76$,
and $0.64$\,dB in the normalized frequency ranges $[0,0.2)$,
$[0.2,0.6)$, and $[0.6,1]$, respectively.
This leads us to a Markov chain that directly targets the residual field as the inference object.

\begin{figure}[!t]
\centering
        \includegraphics[width=\linewidth]{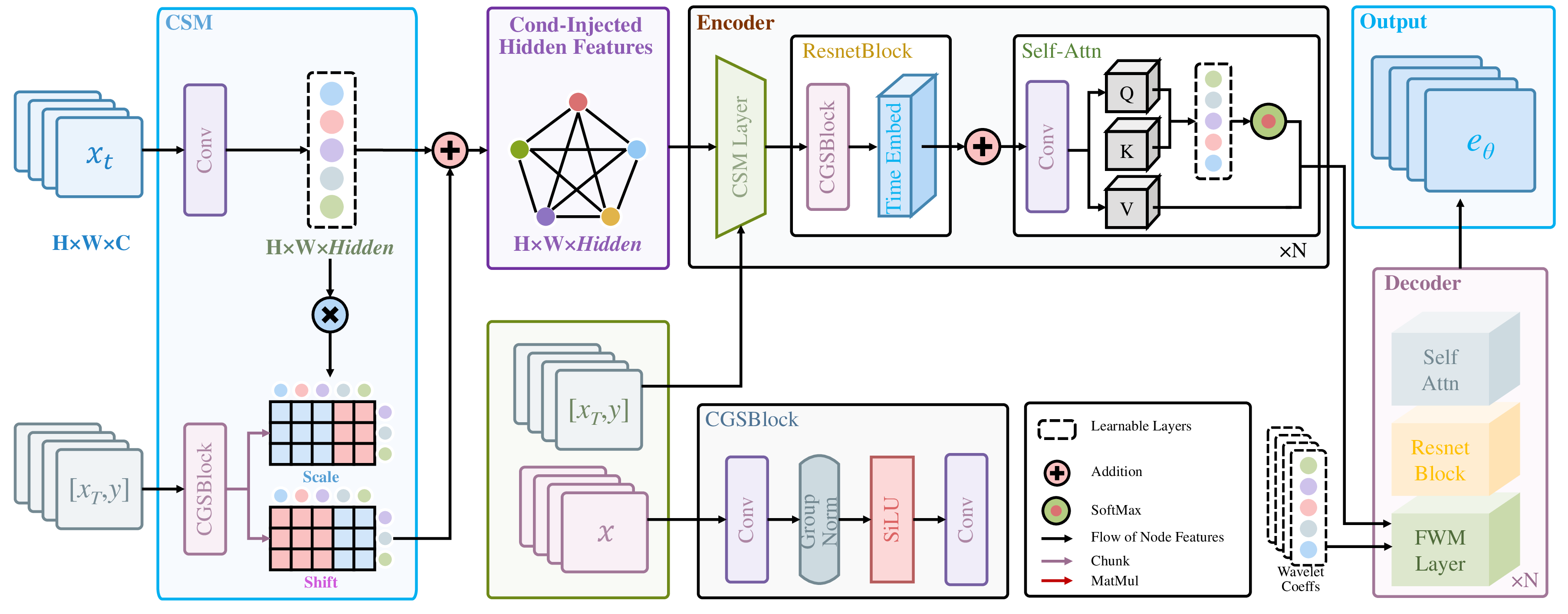}
    \caption{Overview of the model architecture. The noisy input $x_t$ and the condition $[x_T,y]$ (LRMS $x_T$ and PAN $y$) are fed to the network. The coarse-grained style modulation (CSM) injects the condition to form the Cond-Injected Hidden Features; the Encoder (CGSBlock, time embedding, and self-attention, $\times N$) and the Decoder (self-attention, ResNet block, and fine-grained wavelet modulation (FWM) conditioned on DB1 wavelet coefficients, $\times N$) then predict the residual $e_\theta$ (i.e., the estimate $\hat{e}_0$). The HRMS is recovered by adding $e_\theta$ to the LRMS $x_T$.}
    \label{fig: model arch}
\end{figure}

\subsection{Diffusion Prior in the Residual Space} \label{sec: DRF}
\noindent\textbf{Notation.} $x_T\!=\!I_L$ is the (upsampled) LRMS \emph{anchor}, $e_0\!=\!I_H-I_L$ the target residual, $e_t$ its noised version, $x_t\!=\!x_T+e_t$ the network input; $\overline{\alpha}_t\!=\!\sum_{i\le t}\alpha_i$ is the cumulative schedule, $\kappa$ the noise scale.

\noindent\textbf{Forward Process.}
To robustly estimate the transport field $e_0$, we define a diffusion process strictly in the residual space. This length-$T$ Markov chain transforms $e_0$ into $e_T$ under a variance schedule $\alpha_{1},\cdots,\alpha_{T}$ ($\overline{\alpha}_{1}\!\rightarrow\! 0$, $\overline{\alpha}_{T}\!\rightarrow\! 1$); its forward transition is:
\begin{equation} \label{eq: q_one_sample}
q(e_{t}|e_{t-1}, e_{0}) \sim {\cal N}(e_{t-1}-\alpha_{t}e_{0}, \kappa^2\alpha_{t}),~t=1, \cdots, T,
\end{equation}
where $\kappa$ controls the noise variance. The marginal at any timestep $t$ is analytically integrable:
\begin{equation} \label{eq: one_forward_step}
q(e_{t}|e_{0}) \sim {\cal N}((1-\overline{\alpha}_{t})e_{0},\kappa^2\overline{\alpha}_{t}),~t=1,\cdots,T,
\end{equation}
where $\overline{\alpha}_{t}=\sum_{i=1}^{t} \alpha_{i}$.

\begin{figure*}[t]
    \centering
    \includegraphics[width=\linewidth]{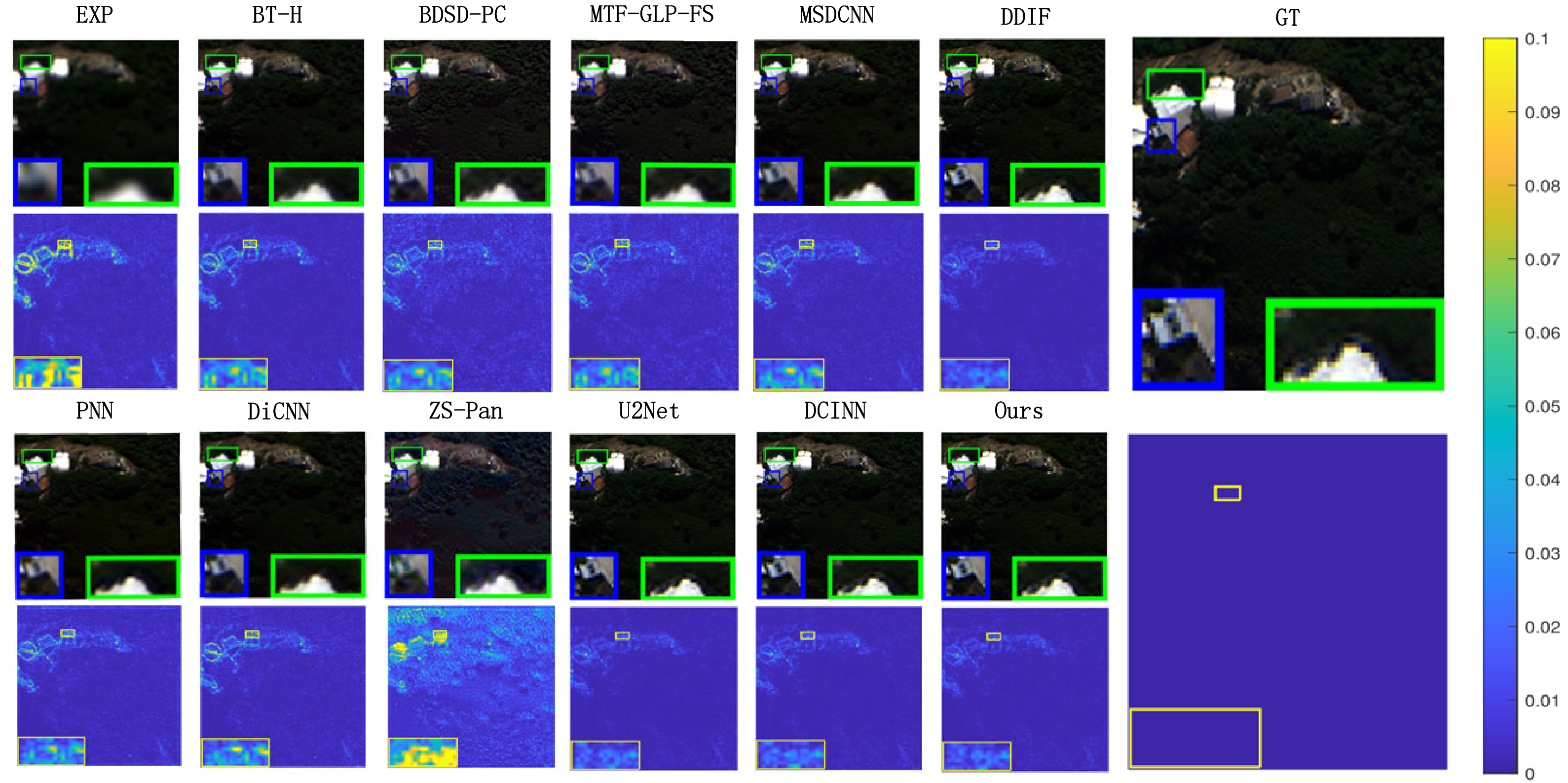}
    \caption{Visual comparisons with previous pansharpening methods on the WorldView-3 dataset. The first and third rows show the RGB bands of the fused images; the second and fourth rows show the error maps between GT and fused images in pseudo-color, with close-ups in red and yellow rectangles. Deeper color in the error map means better performance.}
    \label{fig:wv3_comp}
\end{figure*}

\noindent\textbf{Reverse Process.}
The reverse process estimates the posterior $p_{\theta}(e_{0}|x_{T},c)=\int p(e_{T})\prod_{t=1}^{T} p_{\theta}(e_{t-1}|e_{t},x_{T},c)\,\mathrm{d}e_{1:T}$, starting from the terminal prior $p(e_{T})=\mathcal{N}(0,\kappa^{2}\overline{\alpha}_{T} I)$ of Eq.~\eqref{eq: one_forward_step} (i.e., sampling starts from the anchor with initial noisy input $I_L+e_T$, where $e_T$ is Gaussian), with Gaussian transitions $p_{\theta}(e_{t-1}|e_{t},x_{T},c)=\mathcal{N}(e_{t-1};\mu_\theta,\Sigma_\theta)$, trained by matching the forward posterior via the ELBO. As in Fig.~\ref{fig: model arch}, the condition $c$ uses coarse-grained style (CSM) and fine-grained wavelet (FWM) modulations~\cite{cao2024diffusion}, with $c$ from a \textbf{DB1}~\cite{db1} decomposition of $x_T$ and PAN $y$ into one low- and three high-frequency subbands. The forward posterior is
\begin{equation} \label{eq:reverse}
    q(e_{t-1}|e_{t},e_{0}) \sim \mathcal{N}\!\left(\frac{\overline{\alpha}_{t-1}}{\overline{\alpha}_t} e_{t} + \frac{\alpha_t}{\overline{\alpha}_t} e_{0}, \ \kappa^2 \frac{\overline{\alpha}_{t-1} }{\overline{\alpha}_t}\alpha_t\right),
\end{equation}
and, with the latent input $x_t = x_T + e_t$, the mean is reparameterized through the network $f_\theta$ (full derivation in the supplementary material):
\begin{equation} \label{eq:miu}
\mu_{\theta}(x_{t}, c, t)=\frac{\overline{\alpha}_{t-1}}{\overline{\alpha}_{t}}e_{t}+\frac{\alpha_{t}}{\overline{\alpha}_{t}}f_{\theta}(x_{t}, c, t),\quad \Sigma_{\theta}=\kappa^2 \frac{\overline{\alpha}_{t-1} }{\overline{\alpha}_t}\alpha_t.
\end{equation}

The training objective and the full algorithm are given in the supplementary material.

Unlike ResShift~\cite{yue2024resshift} and RDDM~\cite{liu2024residual}, which use residuals as intermediate variables but ultimately reconstruct the full image $\hat{x}_0$, DRF makes the residual field itself the inference object: it defines the residual as $e_0 = I_H - I_L$ and predicts $\hat{e}_0$ directly, so the anchored diffusion models a residual distribution rather than an image distribution.
\subsection{Model Architecture}
DRF is a conditional diffusion U-Net (Fig.~\ref{fig: model arch}) that takes the noisy latent $x_t = e_t + x_T$ and predicts the residual $e_{\theta}=\hat{e}_0$, recovering the HRMS as $I_H = x_T + e_{\theta}$. Concretely (Fig.~\ref{fig: model arch}), $x_t$ enters a shallow \emph{condition-injected} layer (CSM) rather than a plain convolution; an $N$-block encoder (each block, denoted CGSBlock in Fig.~\ref{fig: model arch}, combines a CSM style block, time embedding, and self-attention) downsamples to the bottleneck, and a symmetric decoder (self-attention + ResNet block + wavelet modulation FWM) upsamples through skip connections to regress $e_\theta$. The condition $[x_T, y]$ enters through CSM in the encoder and FWM in the decoder. DRF adopts both modules from DDIF~\cite{cao2024diffusion}. The supplementary material reports the input-form and SC-I ablations.

\subsubsection{Input Form.}
Feeding the full latent $x_t$ rather than the bare residual noise $e_t$ lowers WV3 SAM from $2.8097$ to $2.7179$ (supplementary material): because $x_t$ already carries the low-frequency $x_T$, the network only has to model the residual detail, which stabilizes the conditioning across timesteps.

\subsubsection{Shallow Cond-Injection (SC-I).} \label{sec: generate model}
Most networks map the input to the hidden space with a plain shallow convolution, which ignores the PAN spatial prior. We instead inject the condition at the shallowest layer via coarse-grained style modulation (CSM), a zero-initialized FiLM scale-and-shift driven by $[x_T, y]$; this early injection improves SAM from $2.7654$ to $2.7179$ (supplementary material). CSM is reused across the encoder, while the decoder applies fine-grained wavelet modulation (FWM), a channel-attention gate conditioned on single-level DB1 (Haar) coefficients---the LL band of $x_T$ with the LH/HL/HH bands of $y$.

\definecolor{best}{rgb}{0.5, 0.69, 0.92}
\definecolor{best2}{rgb}{1.0, 0.8, 0.6}

\newcommand{\best}[1]{\textcolor{black}{\cellcolor{best} {#1}}}
\newcommand{\second}[1]{\textcolor{black}{\cellcolor{best2} {#1}}}
\begin{table*}[t]
    \centering
    {\fontsize{9}{10}\selectfont
    \renewcommand{\arraystretch}{1.12}
    \setlength{\tabcolsep}{2.5pt}
    \begin{tabular}{@{}lccccccc@{}}
        \toprule
        \multirow{2}{*}{Methods}& \multicolumn{4}{c}{Reduced} & \multicolumn{3}{c}{Full} \\
        \cmidrule(lr){2-5}\cmidrule(lr){6-8}
        & SAM ($\pm$ std) & ERGAS ($\pm$ std) & Q8 ($\pm$ std) & SCC ($\pm$ std) & $D_\lambda$ ($\pm$ std) & $D_s$ ($\pm$ std) & QNR ($\pm$ std) \\
        \midrule
        EXP & 5.8001$\pm$1.8811 & 7.1635$\pm$1.8792 & 0.6074$\pm$0.1033 & 0.7440$\pm$0.0288 & 0.0540$\pm$0.0427 & 0.1045$\pm$0.0360 & 0.8479$\pm$0.0618\\
        BDSD-PC & 5.4675$\pm$1.7185 & 4.6549$\pm$1.4667 & 0.8117$\pm$0.1063 & 0.9049$\pm$0.0419 & 0.0625$\pm$0.0235 & 0.0730$\pm$0.0356 & 0.8698$\pm$0.0531 \\
        MTF-GLP-FS & 5.3233$\pm$1.6548 & 4.6452$\pm$1.4441 & 0.8177$\pm$0.1014 & 0.8984$\pm$0.0466 & 0.0206$\pm$0.0082 & 0.0630$\pm$0.0284 & 0.9180$\pm$0.0346 \\
        BT-H & 4.8985$\pm$1.3028 & 4.5150$\pm$1.3315 & 0.8182$\pm$0.1019 & 0.9240$\pm$0.0243 & 0.0574$\pm$0.0232 & 0.0810$\pm$0.0374 & 0.8670$\pm$0.0540 \\
        \midrule
        PNN & 3.6798$\pm$0.7625 & 2.6819$\pm$0.6475 & 0.8929$\pm$0.0923 & 0.9761$\pm$0.0075 & 0.0213$\pm$0.0080 & 0.0428$\pm$0.0147 & 0.9369$\pm$0.0212 \\
        DiCNN & 3.5929$\pm$0.7623 & 2.6733$\pm$0.6627 & 0.9004$\pm$0.0871 & 0.9763$\pm$0.0072 & 0.0362$\pm$0.0111 & 0.0462$\pm$0.0175 & 0.9195$\pm$0.0258 \\
        MSDCNN & 3.7773$\pm$0.8032 & 2.7608$\pm$0.6884 & 0.8900$\pm$0.0900 & 0.9741$\pm$0.0076 & 0.0230$\pm$0.0091 & 0.0467$\pm$0.0199 & 0.9316$\pm$0.0271 \\
        ZS-Pan & 5.3000$\pm$1.2026 & 4.4397$\pm$1.1382 & 0.7846$\pm$0.0770 & 0.9339$\pm$0.0193 & 0.0185$\pm$0.0060 & 0.0279$\pm$0.0141 & \second{0.9542$\pm$0.0188} \\
        SSDiff & 2.8646$\pm$0.5241 & 2.1217$\pm$0.4671 & 0.9125$\pm$0.0874 & 0.9863$\pm$0.0040 & -- & -- & -- \\
        CANNet & 2.9300$\pm$0.5930 & 2.1580$\pm$0.5150 & 0.9200$\pm$0.0840 & -- & -- & -- & -- \\
        RAPNet & 3.3690$\pm$0.7230 & 2.3530$\pm$0.6290 & 0.9020$\pm$0.0910 & 0.9820$\pm$0.0080 & -- & -- & -- \\
        U2Net & 2.8888$\pm$0.5815 & 2.1498$\pm$0.5258 & 0.9197$\pm$0.0811 & 0.9863$\pm$0.0047 & 0.0178$\pm$0.0072 & 0.0313$\pm$0.0075 & 0.9514$\pm$0.0115 \\
        DCINN & 2.9362$\pm$0.5232 & 2.2408 & 0.9192 & 0.9704$\pm$0.0560 & \best{0.0158$\pm$0.0456} & 0.0260$\pm$0.0087 & \best{0.9578$\pm$0.0417} \\
        OTFM & 2.76$\pm$0.52 & 2.03$\pm$0.44 & 0.919$\pm$0.083 & 0.988$\pm$0.003 & -- & -- & -- \\
        DDIF & \second{2.7386$\pm$0.5080} & \second{2.0165$\pm$0.4508} & \second{0.9202$\pm$0.0824} & \second{0.9882$\pm$0.0031} & 0.0258$\pm$0.0187 & \second{0.0231$\pm$0.0075} & 0.9517$\pm$0.0173 \\ \midrule
        DRF (ours) & \best{2.7182$\pm$0.4921} & \best{2.0053$\pm$0.4446} & \best{0.9236$\pm$0.0835} & \best{0.9886$\pm$0.0035} & \second{0.0164$\pm$0.0111} & \best{0.0212$\pm$0.0191} & 0.9531$\pm$0.0286 \\ \midrule
        Ideal value & \textbf{0} & \textbf{0} & \textbf{1} & \textbf{1} & \textbf{0} & \textbf{0} & \textbf{1} \\
        \bottomrule
    \end{tabular}}
    \caption{Result benchmark on the WV3 dataset, evaluated with 20 reduced-resolution samples and 20 full-resolution samples. The \colorbox{best}{best} and \colorbox{best2}{second best} performances are highlighted. The DRF row reports two-step results (SAM $2.7182$); single-step SAM is $2.7183$ (Tab.~\ref{exp: step}).}
    \label{tab: wv3_reduced_full}
\end{table*}

\section{Experiments}
\label{sec:experiments}
\subsection{Datasets}
We evaluate DRF on the standard PanCollection benchmark~\cite{pan_benchmark} at both reduced and full resolution, covering WorldView-3 (WV3, 8 bands), GaoFen-2 (GF2, 4 bands), and QuickBird (QB, 4 bands; reported in the supplementary material).

\subsection{Implementation Details}
We use a cosine schedule~\cite{improved_ddpm} with $s=8\times10^{-3}$
and a default noise scale of $\kappa=1$. For a schedule of $T$ steps,
let $f(t)=\cos^2\!\left(\frac{t/T+s}{1+s}\frac{\pi}{2}\right)$. We set
\begin{equation}
\begin{aligned}
    \beta_t &= \min\!\left\{1-\frac{f(t)}{f(t-1)},\,0.999\right\},\\
    \bar{\alpha}_t &= 1-\prod_{i=1}^{t}(1-\beta_i),
    \qquad t=1,\ldots,T.
\end{aligned}
\end{equation}
Training uses $T=500$. At inference, we rebuild the schedule for the
requested number of evaluations and start at its terminal noise level.
The denoiser receives local label $t-1$ for schedule step $t$, giving
$[0]$ for one evaluation and $[1,0]$ for two evaluations.
The supplementary material reports one-step sensitivity to the inference
noise scale, the network time label, and the training schedule.

Besides, we use spectral angle mapper (SAM)~\cite{sam}, the relative dimensionless global error in synthesis (ERGAS)~\cite{ergas}, the universal image quality index (Q$2^n$)~\cite{q2n} and the spatial correlation coefficient (SCC)~\cite{scc} as fusion metrics for the reduced-resolution dataset. As for the full-resolution datasets, we employ $D_\lambda$, $D_s$, and QNR~\cite{QNR}. The proposed method is implemented in PyTorch 2.1.1 and Python 3.10.13 using the AdamW optimizer with a learning rate of $1\times 10^{-4}$ to minimize the residual reconstruction loss $\lVert\hat{e}_0-e_0\rVert_2^2$ on an Ubuntu operating system with one NVIDIA GeForce RTX4090 GPU. For a fair comparison, all deep-learning baselines follow the standard PanCollection splits and evaluation protocol (with recent 2024--25 baseline numbers taken from their original papers where full-resolution metrics are unreported); in the step-budget study (Tab.~\ref{exp: step}), ResShift is re-implemented on DRF's identical backbone to isolate the sampling paradigm from network capacity.

\subsection{Results on WV3 Dataset}
We compare DRF against traditional baselines (EXP~\cite{EXP}, BDSD-PC~\cite{bdsd-pc}, MTF-GLP-FS~\cite{mtf-glp-fs}, and BT-H~\cite{BT-H}) and DL-based methods including PNN~\cite{pnn}, DiCNN~\cite{dicnn}, MSDCNN~\cite{msdcnn}, ZS-Pan~\cite{cao2024zero}, U2Net~\cite{peng2023u2net}, DCINN~\cite{wang2024general}, SSDiff~\cite{zhong2024ssdiff}, CANNet~\cite{duan2024cannet}, RAPNet~\cite{tang2025rapnet}, DDIF~\cite{cao2024diffusion}, and one-step OTFM~\cite{cao2025otfm} (Tab.~\ref{tab: wv3_reduced_full}). DRF achieves SAM $2.7182$, ERGAS $2.0053$, Q8 $0.9236$, and SCC $0.9886$ at $T{=}2$ (mean SAM $2.7183$ at $T{=}1$), outperforming all compared methods, including OTFM ($2.76$/$2.03$) at the same single-evaluation budget without requiring a specialized UOT-dual objective. Visual error maps (Fig.~\ref{fig:wv3_comp}) confirm closer alignment with GT. At full resolution, DRF attains the best $D_s$ and competitive $D_\lambda$ and QNR.

\subsection{Results on GaoFen-2 Dataset}
On the 20 reduced-resolution GaoFen-2 scenes from PanCollection,
DRF attains the lowest reported mean SAM ($0.6012$) and ERGAS
($0.5255$) among the methods in Tab.~\ref{tab: gf2_reduced}.
These values are $6.18\%$ and $7.29\%$ lower than those of
DDIF~\cite{cao2024diffusion}, respectively. DRF also attains the
highest reported mean Q4 in the table ($0.9881$).
Step-robustness also holds here: cutting $500\!\rightarrow\!2$ steps shifts SAM by $<10^{-3}$ on both GF2 and QB.
The supplementary material reports full-resolution metrics for GF2 and QB and visual comparisons on all three sensors.

\begin{table}[t]
  \centering
    {\fontsize{9}{10}\selectfont
    \renewcommand{\arraystretch}{1.12}
    \setlength{\tabcolsep}{1.5pt}
    \begin{tabular}{@{}lccc@{}}
        \toprule
        Methods & SAM$\downarrow$ & ERGAS$\downarrow$ & Q4$\uparrow$ \\
        \midrule
        EXP & 1.8200 & 2.3691 & 0.8034\\
        BDSD-PC & 1.7110$\pm$0.3210 & 1.7025$\pm$0.4056 & 0.8932$\pm$0.0308\\
        BT-H & 1.6810$\pm$0.3168 & 1.5524$\pm$0.3642 & 0.9089$\pm$0.0292 \\
        \midrule
        PNN & 1.0477$\pm$0.2264 & 1.0572$\pm$0.2355 & 0.9604$\pm$0.0100\\
        DiCNN & 1.0525$\pm$0.2310 & 1.0812$\pm$0.2510 & 0.9594$\pm$0.0101\\
        MSDCNN & 1.0472$\pm$0.2210 & 1.0413$\pm$0.2309 & 0.9612$\pm$0.0108\\
        ZS-Pan & 2.4120$\pm$0.4696 & 2.2373$\pm$0.0221 & 0.8779$\pm$0.0384\\ %
        U2Net & 0.6998$\pm$0.1328 & 0.6292$\pm$0.1165 & 0.9844$\pm$0.0054\\
        DCINN & 0.6894$\pm$0.1055 & 0.6134$\pm$0.0221 & 0.9856$\pm$0.0057\\
        OTFM & 0.64$\pm$0.12 & 0.57$\pm$0.11 & 0.985$\pm$0.007\\
        DDIF & 0.6408$\pm$0.1203 & 0.5668$\pm$0.1010 & 0.9855$\pm$0.0078 \\ \midrule
        \textbf{DRF (ours)}
            & \textbf{0.6012}$\pm$0.1217 & \textbf{0.5255}$\pm$0.1005
            & \textbf{0.9881}$\pm$0.0376 \\ %
        \bottomrule
    \end{tabular}}
    \caption{Reduced-resolution results on 20 GaoFen-2 scenes (mean $\pm$ standard deviation across scenes where reported). Bold indicates the best reported mean in each column.}
    \label{tab: gf2_reduced}
\end{table}

\noindent\textbf{Cross-sensor summary.}
Across all three sensors, DRF consistently improves reduced-resolution SAM/ERGAS over DDIF (by $0.0204/0.0112$ on WV3, $0.0396/0.0413$ on GF2, and $0.0237/0.0286$ on QB) and one-step OTFM (by $0.0418/0.0247$, $0.0388/0.0445$, and $0.0641/0.0463$, respectively).

\subsection{Ablation Studies}

\noindent\textbf{Diffusion algorithm.}
We evaluate how sampling quality depends on the step budget and the sampling algorithm (Tab.~\ref{exp: step}). Reducing DRF from 500 steps to a \textbf{single} evaluation raises mean SAM from $2.7180$ to $2.7183$, only $0.0004$ above the reported 15-step result. The mean paired increase of $3.3\times10^{-4}$ is statistically detectable (Wilcoxon signed-rank test, $p<0.001$) and small relative to DRF's SAM lead over DDIF. Single-step SAM varies by only $10^{-4}$ across five noise seeds (supplementary material).

We also compare against other diffusion samplers in Tab.~\ref{exp: step}: at a \textbf{single} evaluation ($T{=}1$, $0.07$\,s) DRF attains SAM $2.7183$, surpassing the previous best DDIF ($2.7386$ at 500 steps) and matching the one-step OTFM setting at higher fidelity. Truncating the baselines forfeits their SOTA standing: at $T{=}2$ both $\text{DDIF}_{\text{DDIM}}$ ($2.7717$) and ResShift ($2.7596$) fall below the $500$-step DDIF and below DRF. Because DRF models the residual \emph{distribution} along a near-linear transport, the second step is redundant ($T{=}1$ within $10^{-4}$ SAM of $T{=}2$); we deploy $T{=}1$. Since ResShift here shares DRF's backbone, DRF's edge at equal cost isolates the residual-transport gain, while a single evaluation uses ${\sim}130\times$ fewer FLOPs than native $500$-step DDIF (supplementary material).

\noindent\textbf{Capacity and feedforward controls on WV3.}
To separate our formulation from network capacity and timestep conditioning, we evaluate two controls on the 20 reduced-resolution WV3 test scenes under a common evaluation script (full metrics in the supplementary material). A capacity-matched DDIF ($40.78$M parameters, 500 evaluations) yields SAM/ERGAS of $2.7428/2.0133$, compared with $2.7183/2.0030$ for one-step DRF ($40.90$M parameters; mean paired SAM gap $0.02446$, 95\% bootstrap CI $[0.01448,\,0.03540]$, Wilcoxon $p=0.000168$). Removing timestep conditioning from DRF's backbone and training at fixed $\sigma=\sqrt{0.999}$ degrades SAM/ERGAS to $2.8342/2.0830$, with DRF achieving lower SAM on 19/20 scenes and better ERGAS, Q8, SCC, and PSNR on all 20 scenes.

\noindent\textbf{Image-space vs.\ residual-space prediction.}
To check whether the gain comes from the diffusion process or from the residual space, we keep the network, conditioning, schedule, and steps ($T{=}15$) identical and change only the target: predicting the full image $\hat{x}_0$ yields SAM $2.8311$ vs.\ $2.7179$ for the residual $\hat{e}_0$ (Tab.~\ref{ablatio: target}). This confirms that the performance gain stems primarily from modeling the residual space rather than diffusion alone, distinguishing DRF from ResShift-style $\hat{x}_0$ prediction.

\begin{table}[t]
\centering
{\fontsize{9}{10}\selectfont
\setlength{\tabcolsep}{4pt}
\begin{tabular}{@{}lcccc@{}}
\toprule
Prediction target & SAM$\downarrow$ & ERGAS$\downarrow$ & PSNR$\uparrow$ & SCC$\uparrow$ \\ \midrule
Image ($\hat{x}_0$) & 2.8311 & 2.1176 & 39.0372 & 0.9841 \\
Residual ($\hat{e}_0$, Ours) & \best{2.7179} & \best{2.0025} & \best{39.6755} & \best{0.9886} \\
\bottomrule
\end{tabular}}
\caption{Image-space vs.\ residual-space prediction on the WV3 dataset ($T{=}15$). The backbone, noise schedule, and sampling steps are identical; \emph{only} the prediction target differs. The \colorbox{best}{best} results are highlighted.}
\label{ablatio: target}
\end{table}

\noindent\textbf{SC-I and $x_t$.}
We ablate the input form ($e_t$ vs.\ $x_t$) and the Shallow Cond-Injection (SC-I): using $x_t$ as input and adding SC-I each improve fidelity, and the full design attains the best SAM $2.7179$ (at $T{=}15$; full table in the supplementary material).

\begin{table}[t]
\centering
{\fontsize{9}{10}\selectfont
\renewcommand{\arraystretch}{1.12}
\setlength{\tabcolsep}{2.8pt}
\begin{tabular}{@{}lccccc@{}}
\toprule
Algorithm & $T$ & Avg Time (s) & SAM$\downarrow$ & ERGAS$\downarrow$ & PSNR$\uparrow$ \\ \midrule
$\text{DDIF}_{\text{DDPM}}$ & 500 & 25.4893 & 2.7386 & 2.0165 & 39.5941 \\
$\text{DDIF}_{\text{DDIM}}$ & 25  & 0.8098  & 2.7656 & 2.0463 & 39.4722 \\
$\text{DDIF}_{\text{DDIM}}$ & 2   & 0.1422  & 2.7717 & 2.0543 & 39.4721 \\
ResShift    & 15  & 3.7419  & 2.7551 & 2.0281 & 39.3854 \\
ResShift    & 10  & 1.7687  & 2.7552 & 2.0281 & 39.3853 \\
ResShift    & 2   & 0.2697  & 2.7596 & 2.0609 & 39.3853 \\
DRF         & 500 & 57.8709 & \second{2.7180} & \second{2.0051} & \best{39.6768} \\
DRF         & 15  & 1.7658  & \best{2.7179} & \best{2.0025} & 39.6755 \\
DRF         & 10  & 1.1876  & \second{2.7180} & 2.0052 & \second{39.6766} \\
DRF         & 2   & 0.2660  & 2.7182 & 2.0053 & 39.6760 \\
DRF         & 1   & \textbf{0.0709} & 2.7183 & 2.0055 & 39.6751 \\
\bottomrule
\end{tabular}}
\caption{Sampling-algorithm and step-budget comparison on WV3. ResShift is re-implemented on DRF's \emph{identical} backbone ($40.9$M params, with SC-I), while DDIF uses its native architecture. \colorbox{best}{Best}/\colorbox{best2}{second} SAM/ERGAS/PSNR are highlighted; the fastest runtime is in bold. At $T{=}1$, DRF retains SOTA quality at ${\sim}360\times$ lower latency than 500-step DDIF.}
\label{exp: step}
\end{table}

\section{Discussion}

\noindent\textbf{Generalization.} Zero-shot transfer to an unseen sensor (WorldView-2, model trained only on WV3) stays competitive with DL baselines and even leads on full-resolution $D_\lambda$/$D_s$/QNR; full results are in the supplementary material.

\newcommand{\cmark}{\ding{51}}%
\newcommand{\xmark}{\ding{55}}%

\subsection{Why a Single Step Suffices: A Straight Transport Trajectory}
\label{sec: why2step}

On WV3, reducing the sampling budget from 500 steps to one or two
has little effect on mean SAM (Tab.~\ref{exp: step}). The geometry of
the realized transport path helps explain this result.

\noindent\textbf{Setup.}
The deterministic inference trajectory follows the probability-flow ODE
$\dot{x}_t = v(x_t,t)$ transporting the LRMS $I_L$ to the HRMS $I_H$.
A first-order (Euler) discretization with $N$ uniform steps incurs the
standard global error bound
\begin{equation}
\label{eq: euler_bound}
\big\| x_N - x(1) \big\|
\;\le\; \frac{1}{2N}\int_0^1 \big\| \dot{v}(x_t,t) \big\|\,dt,
\end{equation}
where $\dot{v} = \partial_t v + (\partial_x v)\,v$, so the integration error is controlled by the trajectory curvature
$\int_0^1\!\|\dot v\|\,dt$. Since low spatial curvature (turning angle ${\approx}0$, ratio ${\approx}1$) bounds direction rather than speed, we use straightness as a geometric diagnostic alongside direct empirical evaluation of the few-step error.

\noindent\textbf{A direct, parametrization-free measurement.}
We measure the geometry of the deterministic (posterior-mean)
trajectory $\{x_t\}$ the sampler traverses:
the \emph{path-straightness ratio} (path length over straight-line chord;
$1.0$ is straight) and the per-step \emph{turning angle} ($0^\circ$ is straight).

\noindent\textbf{The DRF trajectory is essentially a straight line.}
On WV3, DRF attains a path ratio of $\mathbf{1.000}$ with a mean turning angle
of $\mathbf{0.02^\circ}$ (max $0.16^\circ$): the realized transport barely
changes direction. On the same 20 WV3 scenes, mean SAM increases
from $2.7180$ at $T{=}500$ to $2.7183$ at $T{=}1$
(Tab.~\ref{exp: step}). The mean paired increase is small
($3.3\times10^{-4}$, 95\% bootstrap CI $[2.15,\,4.64]\times10^{-4}$)
and statistically detectable (two-sided Wilcoxon signed-rank test,
$p<0.001$).

\noindent\textbf{Prediction stability and anchor quality.}
In a separate evaluation on 20 WV3 scenes, we tracked the residual
estimate $r_k$ at each of 15 reverse evaluations. With clean anchors,
the relative deviation from the final estimate,
$\lVert r_k-r_{15}\rVert_2/\lVert r_{15}\rVert_2$, averaged
$0.299\%$ over steps and scenes.

We blurred the upsampled LRMS anchor with a Gaussian filter
($\sigma=2$ HR pixels) or shifted it horizontally by two HR pixels.
Within each scene, we held the PAN image and initial noise draw fixed
across conditions. For clean, blurred, and shifted anchors, the mean
turning angles along the 15-step trajectories were $0.0189^\circ$,
$0.0351^\circ$, and $0.0334^\circ$, respectively. The corresponding
one-step SAM values were $2.7184$, $4.3329$, and $4.6993$.
All three trajectories remained nearly straight, even as degrading
the anchor substantially increased spectral error.

\noindent\textbf{Straightness comes from the anchored prior, not the residual
target.} We vary the prior (LRMS-anchored vs.\ pure Gaussian noise) and the target (residual vs.\ full image) independently and measure the same
geometry (Tab.~\ref{tab: traj_geom}). \emph{(i)} Anchored models are straight
regardless of target (ratio $1.000$), whereas noise-initialized diffusion (DDIF)
bends sharply near both endpoints (turning angles up to ${\sim}65^\circ$, ratio
${\sim}1.15$). \emph{(ii)} Switching the DDIF target barely changes its geometry
($1.153$ vs.\ $1.156$). Straightness is thus governed by \emph{where the
trajectory starts}: an LRMS-anchored prior already lies on the data manifold, so
the path avoids the high-curvature end-of-path turns where large Euler steps
fail. This explains why DDIF needs hundreds of steps and drops below DRF once
truncated to DDIM-2 (Tab.~\ref{exp: step}), a gap that also reproduces on GaoFen-2 and
QuickBird (supplementary material).

\noindent\textbf{What the residual target buys.}
The residual formulation does not make the path straighter (the anchored
image-space variant is equally straight, ratio $1.000$); rather, it improves
the \emph{endpoint} accuracy (SAM $2.718$ vs.\ $2.831$, Tab.~\ref{ablatio: target}).
Thus, the anchored prior enables few-step transport along a straight path, while the residual target improves endpoint accuracy.

\begin{table}[t]
\centering
\renewcommand{\arraystretch}{1.15}
\setlength{\tabcolsep}{3pt}
\begin{tabular}{@{}lccc@{}}
\toprule
Model (prior, target) & \makecell{Path\\ratio $\downarrow$} & \makecell{Mean turn\\(deg) $\downarrow$} & \makecell{Max turn\\(deg)} \\
\midrule
DDIF (noise, $\hat{x}_0$)      & 1.156 & 5.89 & 64.9 \\
DDIF (noise, $\hat{e}_0$)   & 1.153 & 5.95 & 65.2 \\
x0 abl.\ (anchored, $\hat{x}_0$) & \textbf{1.000} & \textbf{0.02} & \textbf{0.16} \\
\textbf{DRF (anchored, $\hat{e}_0$)} & \textbf{1.000} & \textbf{0.02} & \textbf{0.16} \\
\bottomrule
\end{tabular}
\caption{Geometry of the deterministic transport trajectory on WV3, measured
directly on the realized path (parametrization-free). Path ratio $1.0$ and
turning angle $0^\circ$ denote a perfectly straight line. Straightness is
governed by the anchored prior, not the prediction target.}
\label{tab: traj_geom}
\end{table}

\section{Conclusion}
We introduce DRF, a Deterministic Residual Flow for pansharpening that decouples residual-space prior estimation from deterministic image-space transport. DRF outperforms recent state-of-the-art fusion methods in a single training stage without reflow or distillation, and maintains its 500-step fidelity at a single network evaluation. Future work will explore extending DRF to misregistered inputs and broader constrained image restoration tasks.

\section*{Acknowledgments}
This research is supported by the Project of the Department of Science and Technology of Sichuan Province (Grant No.~2025YFNH0001). The first author would also like to thank TaoTao for her constant encouragement and support.

{\small\FloatBarrier
}

\end{document}


\maketitle
\appendix
This document provides the training algorithm and objective derivation
(App.~\ref{app:algorithm}), an efficiency breakdown (App.~\ref{app:eff}),
statistical-significance analysis (App.~\ref{app:stat}), cross-sensor results
and trajectory geometry, and the input-form/SC-I ablation, all supporting the
main paper.
\section{Algorithm and Training Objective}
\label{app:algorithm}
Algorithm~\ref{alg:drf} summarizes DRF training and (single-step) inference. The training objective follows from the ELBO of the anchored residual chain. Matching the parameterized reverse mean $\mu_\theta$ to the analytic forward posterior mean given in the main paper makes each intermediate-step KL term $\mathrm{KL}\!\left(q(e_{t-1}|e_t,e_0)\,\|\,p_\theta(e_{t-1}|e_t,x_T,c)\right)$ reduce to a weighted squared error between the two means. Since both share the coefficient $\alpha_t/\overline{\alpha}_t$ on the residual term, the KL simplifies to $w_t\,\lVert f_\theta(x_t,c,t)-e_0\rVert_2^2$ with $w_t=\tfrac{1}{2}\big(\tfrac{\alpha_t}{\overline{\alpha}_t}\big)^2/\Sigma_\theta$. Following common diffusion practice we drop the $t$-dependent weight (set $w_t{=}1$), giving the simple residual-prediction loss used in all experiments:
\begin{equation}\label{eq:loss}
\mathcal{L}(\theta)=\mathbb{E}_{t,\,e_0,\,e_t}\big\lVert f_\theta(x_t,c,t)-e_0\big\rVert_2^2 .
\end{equation}
At inference, because the realized transport is near-straight, the deployed single evaluation uses the rebuilt one-step schedule and its local zero-based time label $t=0$ to yield $\hat{e}_0$, and the HRMS is recovered by the deterministic addition $I_H=I_L+\hat{e}_0$.

\begin{algorithm}[H]
\caption{DRF training and single-step inference}
\label{alg:drf}
\textbf{Training:}
\begin{algorithmic}[1]
\STATE \textbf{input:} pairs $(I_L,I_H,\text{PAN})$, schedule $\{\overline{\alpha}_t\}$, scale $\kappa$
\REPEAT
\STATE $e_0 \leftarrow I_H-I_L$;\quad $t\sim\mathcal{U}\{1,\dots,T\}$
\STATE $e_t \sim \mathcal{N}\!\big((1-\overline{\alpha}_t)e_0,\,\kappa^2\overline{\alpha}_t I\big)$;\quad $x_t \leftarrow I_L+e_t$
\STATE $c \leftarrow [I_L,\text{PAN},\text{DB1 features}]$
\STATE step on $\nabla_\theta \lVert f_\theta(x_t,c,t-1)-e_0\rVert_2^2$ \hfill(Eq.~\eqref{eq:loss})
\UNTIL{converged}
\end{algorithmic}
\textbf{Inference ($T{=}1$):}
\begin{algorithmic}[1]
\STATE $c \leftarrow [I_L,\text{PAN},\text{DB1 features}]$
\STATE $e_T \sim \mathcal{N}(0,\kappa^2\overline{\alpha}_T I)$;\quad $x_T \leftarrow I_L+e_T$
\STATE $\hat{e}_0 \leftarrow f_\theta(x_T,c,0)$ using $I_L$ for self-conditioning
\STATE \textbf{return} $I_H \leftarrow \mathrm{clip}(I_L+\hat{e}_0,0,1)$
\end{algorithmic}
\end{algorithm}

\section{Efficiency: Parameters, FLOPs, and Latency}
\label{app:eff}
Table~\ref{tab:efficiency} reports model size, per-step compute and end-to-end latency on $256\times256$ WV3 inputs (batch 1). DRF and ResShift use the same 40.9M-parameter backbone and require 527.7 GFLOPs per call. DRF obtains SAM 2.7183 with one call, and ResShift obtains 2.7596 with two. Native DDIF costs less per call, but sampling 500 times takes 25.49 s and 68.9 TFLOPs. DRF uses 0.071 s and 0.53 TFLOPs. Truncating DDIF to two evaluations gives SAM 2.7717.

\begin{table}[H]
\centering
\caption{Efficiency on WV3 ($256\times256$, single GPU, batch~1). FLOPs/step is per network evaluation; total FLOPs $=$ FLOPs/step $\times$ NFE. DRF and the ResShift baseline share one backbone. DRF is deployed at $T{=}1$.}
\label{tab:efficiency}
\setlength{\tabcolsep}{5pt}
\renewcommand{\arraystretch}{1.15}
\resizebox{\linewidth}{!}{\begin{tabular}{@{}lccccc@{}}
\toprule
Method & Params~(M) & FLOPs/step~(G) & NFE & Total~FLOPs~(T) & Latency~(s) \\ \midrule
$DDIF_{DDPM}$ & 10.4 & 137.8 & 500 & 68.9 & 25.49 \\
$DDIF_{DDIM}$ & 10.4 & 137.8 & 2 & 0.28 & 0.142 \\
ResShift & 40.9 & 527.7 & 2 & 1.06 & 0.270 \\
\textbf{DRF (ours)} & 40.9 & 527.7 & \textbf{1} & \textbf{0.53} & \textbf{0.071} \\
\bottomrule
\end{tabular}}
\end{table}

\section{Statistical Significance of the Step Budget}
\label{app:stat}
Across 20 WV3 scenes, reducing the budget from 500 evaluations to one increases mean SAM by $0.00033$ (paired bootstrap $95\%$ CI $[0.0002,0.0005]$, maximum absolute difference $0.0012$). The two-sided Wilcoxon signed-rank test detects this small change ($p<0.001$). Across five initial noise seeds, the one-step mean SAM varies by about $10^{-4}$. The per-image bootstrap $95\%$ CIs for one-step SAM and ERGAS are $[2.49,2.92]$ and $[1.82,2.21]$, respectively.

\section{Generalization to WorldView-2 (Zero-shot)}
We train DRF on WV-3 and evaluate directly on the unseen WorldView-2 sensor without any fine-tuning. As shown in Tab.~\ref{tab: wv2_reduced_full}, DRF stays competitive with DL-based baselines, indicating robust cross-sensor generalization.
\begin{table*}[tp]
    \centering
    \caption{Zero-shot generalization to WorldView-2 (model trained on WV-3). The \colorbox{best}{best} and \colorbox{best2}{second best} performances are highlighted.}
    \label{tab: wv2_reduced_full}
    \setlength{\tabcolsep}{3pt}
    \renewcommand{\arraystretch}{1.2}
    \resizebox{\linewidth}{!}{
    \begin{tabular}{l|cccc|ccc}
        \toprule
        \multirow{2}{*}{Methods}& \multicolumn{4}{c|}{Reduced} & \multicolumn{3}{c}{Full} \\  & SAM($\pm$ std) & ERGAS($\pm$ std) & Q8($\pm$ std) & SCC($\pm$ std) & $D_\lambda$($\pm$ std) & $D_s$($\pm$ std) & QNR($\pm$ std) \\
        \midrule
    PNN~\cite{pnn} &7.1158$\pm$1.6812& 5.6152$\pm$0.9431& 0.7619$\pm$0.0928&0.8782$\pm$0.0175& 0.1484$\pm$0.0957      & 0.0771$\pm$0.0169 & 0.7869$\pm$0.0959 \\
     MSDCNN~\cite{msdcnn} &6.0064$\pm$0.6377 &4.7438$\pm$0.4939 &\second{0.8241$\pm$0.0799} &0.8972$\pm$0.0109 & 0.0589$\pm$0.0421      & \second{0.0290$\pm$0.0138} & {0.9143$\pm$0.0516} \\
     DiCNN~\cite{dicnn} &6.9216$\pm$0.7898 &6.2507$\pm$0.5745 &0.7205$\pm$0.0746 &0.8552$\pm$0.0289& 0.1412$\pm$0.0661      & 0.1023$\pm$0.0195 & 0.7700$\pm$0.0505 \\
     DCFNet~\cite{dcfnet} &5.6194$\pm$0.6039 &\best{4.4887$\pm$0.3764} &\best{0.8292$\pm$0.0815} &\best{0.9154$\pm$0.0083} & 0.0649$\pm$0.0357 & 0.0700$\pm$0.0219 & 0.8690$\pm$0.0233 \\
     CTINN~\cite{ctinn} & 6.4312$\pm$0.6219 & 4.6829$\pm$0.4713 & 0.8103$\pm$0.0891 & \second{0.9139$\pm$0.0110} & 0.1722$\pm$0.0373 & 0.0375$\pm$0.0065 & 0.7967$\pm$0.0360 \\
     MMNet~\cite{mmnet} & 6.6109$\pm$0.3209 & 5.2213$\pm$0.2133 & 0.8143$\pm$0.0790 & 0.9136$\pm$0.0201 & 0.0897$\pm$0.0340 & 0.0688$\pm$0.0209 & 0.8476$\pm$0.0569 \\
     DDIF~\cite{cao2024diffusion} &\second{5.3827$\pm$0.5737} & {4.6712$\pm$0.4155} & 0.8217$\pm$0.0777 &0.8993$\pm$0.0129 & \second{0.0313$\pm$0.0376} & {0.0312$\pm$0.0111} & \second{0.9388$\pm$0.0453} \\
      \midrule
     \textbf{DRF (ours)} &\best{5.3758$\pm$0.5979} & \second{4.5615$\pm$0.4205} & 0.8203$\pm$0.1016 &0.9096$\pm$0.0120 & \best{0.0300$\pm$0.0184} & \best{0.0249$\pm$0.0109} & \best{0.9461$\pm$0.0273} \\
     \midrule
        Ideal value    & \textbf{0}   & \textbf{0}  & \textbf{1}  & \textbf{1}  & \textbf{0}   & \textbf{0}  & \textbf{1} \\
        \bottomrule
    \end{tabular}
    }
\end{table*}

\section{Results on QuickBird (Reduced-Resolution)}
On the QB dataset (20 reduced-resolution test images from PanCollection), DRF again attains the best fidelity, as shown in Tab.~\ref{tab: qb_reduced}. Compared with the leading methods U2Net~\cite{peng2023u2net}, DCINN~\cite{wang2024general}, DDIF~\cite{cao2024diffusion}, and the one-step OTFM~\cite{cao2025otfm}, DRF improves SAM by $0.4164^\circ$/$0.0987^\circ$/$0.0237^\circ$/$0.0641^\circ$, respectively.
\begin{table}[H]
   \centering
   \caption{Result benchmark on the QB dataset with 20 reduced-resolution samples. The \colorbox{best}{best} and \colorbox{best2}{second best} are highlighted.}
   \label{tab: qb_reduced}
   \setlength{\tabcolsep}{3pt}
   \renewcommand{\arraystretch}{1.15}
   \resizebox{\linewidth}{!}{
         \begin{tabular}{l|ccc}
        \toprule
        Methods & SAM($\pm$ std) & ERGAS($\pm$ std) & Q4($\pm$ std)\\
        \midrule
        EXP~\cite{EXP} &  8.4354$\pm$1.9253 & 11.8368$\pm$1.9090 & 0.5667$\pm$0.0766\\
        BDSD-PC~\cite{bdsd-pc}       & 8.2620$\pm$2.0497 & 7.5420$\pm$0.8138 & 0.8323$\pm$0.1013\\
        BT-H~\cite{BT-H}            & 7.1943$\pm$1.5523 & 7.4008$\pm$0.8378 & 0.8326$\pm$0.0880\\ \midrule
        PNN~\cite{pnn}             & 5.2054$\pm$0.9625 & 4.4722$\pm$0.3734 & 0.9180$\pm$0.0938\\
        DiCNN~\cite{dicnn}           & 5.3795$\pm$1.0266 & 5.1354$\pm$0.4876 & 0.9042$\pm$0.0942\\
        MSDCNN~\cite{msdcnn} & 5.1471$\pm$0.9342 & 4.3828$\pm$0.3400 & 0.9188$\pm$0.0966\\
        ZS-Pan~\cite{cao2024zero}          & {7.7968$\pm$0.6588} & {8.3373$\pm$1.0220} & {0.9165$\pm$0.0860}\\
        U2Net~\cite{peng2023u2net}          & {4.7423$\pm$0.9850} & {4.5461$\pm$1.0962} & {0.9224$\pm$0.0873}\\
        DCINN~\cite{wang2024general}          & {4.4246$\pm$0.2731} & {3.5729$\pm$0.0071} & {0.9367$\pm$0.0868}\\
        OTFM~\cite{cao2025otfm}  & {4.39$\pm$0.76} & {3.54$\pm$0.28} & \second{0.938$\pm$0.088}\\
        DDIF~\cite{cao2024diffusion}  & \second{4.3496$\pm$0.7313} & \second{3.5223$\pm$0.2703} & {0.9375$\pm$0.0904}\\ \midrule
        \textbf{DRF (ours)}  & \best{4.3259$\pm$0.7330} & \best{3.4937$\pm$0.2815} & \best{0.9432$\pm$0.0847}\\ \midrule
        Ideal value    & \textbf{0}   & \textbf{0}  & \textbf{1}\\
        \bottomrule
    \end{tabular}
    }
\end{table}

\section{Cross-Sensor Trajectory Geometry}
Table~\ref{tab: traj_geom_xsensor} compares the posterior-mean trajectories of DRF and DDIF on three sensors. DRF has a path ratio of $1.000$ on each sensor and a mean turning angle of at most $0.023^\circ$. For noise-initialized DDIF, the path ratio ranges from $1.023$ to $1.153$ and the mean turn from $3.54^\circ$ to $5.95^\circ$.

\begin{table}[H]
   \centering
   \caption{Deterministic transport geometry across sensors, measured directly on
   the realized path (parametrization-free). Path ratio $1.0$ and turning angle
   $0^\circ$ denote a perfectly straight line.}
   \label{tab: traj_geom_xsensor}
   \setlength{\tabcolsep}{3pt}
   \renewcommand{\arraystretch}{1.2}
   \resizebox{\linewidth}{!}{
   \begin{tabular}{l|l|ccc}
    \toprule
    Sensor & Model (prior) & Path ratio $\downarrow$ & Mean turn ($^\circ$) $\downarrow$ & Max turn ($^\circ$) \\
    \midrule
    \multirow{2}{*}{WV3} & DDIF (noise)    & 1.153 & 5.95 & 65.2 \\
                         & \textbf{DRF (anchored)} & \textbf{1.000} & \textbf{0.02} & \textbf{0.16} \\
    \midrule
    \multirow{2}{*}{GF2} & DDIF (noise)    & 1.023 & 4.61 & 73.3 \\
                         & \textbf{DRF (anchored)} & \textbf{1.000} & \textbf{0.013} & \textbf{0.07} \\
    \midrule
    \multirow{2}{*}{QB}  & DDIF (noise)    & 1.035 & 3.54 & 76.2 \\
                         & \textbf{DRF (anchored)} & \textbf{1.000} & \textbf{0.023} & \textbf{0.17} \\
    \bottomrule
    \end{tabular}
    }
\end{table}

\section{Input Form and SC-I Ablation (WV3)}
Table~\ref{ablatio: sc} ablates the network input form ($e_t$ vs.\ $x_t$) and the Shallow Cond-Injection (SC-I). Feeding the full latent $x_t$ and adding SC-I each improve fidelity; the full design attains the best SAM $2.7179$.
\begin{table}[H]
\centering
\setlength{\tabcolsep}{8pt}
\renewcommand{\arraystretch}{1.2}
\resizebox{\linewidth}{!}{\begin{tabular}{@{}cc|cccc@{}}
\toprule
input & SC-I & SAM & ERGAS & PSNR & SCC \\ \midrule
   $e_t$ & \cmark & 2.8097 & 2.0481 & 39.4431 & 0.9755 \\
  $x_t$ & \xmark & 2.7654 & 2.0433 & 39.5134 & 0.9880 \\
  $x_t$ & \cmark & \best{2.7179} & \best{2.0025} & \best{39.6755} & \best{0.9886} \\
\bottomrule
\end{tabular}}
\caption{Ablation of input form ($e_t$ vs.\ $x_t$) and SC-I on WV3. The \colorbox{best}{best} results are highlighted.}
\label{ablatio: sc}
\end{table}

\section{Controlled Comparisons on WV3}
The fixed-noise feedforward control uses DRF's U-Net, PAN/LRMS conditioning, CSM/FWM and residual target. We remove timestep conditioning and its affine layers and resample Gaussian noise at fixed standard deviation $\sqrt{0.999}$. For the capacity control we double native DDIF's inner width from 32 to 64, keeping its residual prediction objective and 500-step DDPM sampler. We trained each control once for 70,000 updates with effective batch size 24. Both control objectives include the output range penalty (weight 10,000). Both controls used 1,080 held-out validation patches for checkpoint selection. DRF training monitored test-scene SAM.

\begin{table*}[tp]
\centering
\caption{WV3 reduced-resolution controls. All rows use the same ordered scenes and evaluation code. The feedforward control and DRF each use one network evaluation.}
\label{tab:controls}
\begin{tabular}{lrrrrrrr}
\toprule
Method & Params (M) & NFE & SAM $\downarrow$ & ERGAS $\downarrow$ & Q8 $\uparrow$ & SCC $\uparrow$ & PSNR (dB) $\uparrow$\\
\midrule
Fixed-noise feedforward & 40.57 & 1 & 2.8342 & 2.0830 & 0.9162 & 0.9875 & 39.3277\\
DDIF (widened) & 40.78 & 500 & 2.7428 & 2.0133 & 0.9202 & 0.9882 & 39.6215\\
DRF & 40.90 & 1 & 2.7183 & 2.0030 & 0.9204 & 0.9884 & 39.6749\\
\bottomrule
\end{tabular}
\end{table*}

DRF improves SAM on 19 of 20 scenes relative to the feedforward control and each of the other four metrics on all 20. For the widened DDIF comparison we bootstrap the 20 paired differences with replacement (100,000 draws) and apply a two-sided Wilcoxon signed-rank test. The mean DDIF-minus-DRF SAM difference is $0.02446$ ($95\%$ percentile interval $[0.01448,0.03540]$, $p=0.000168$). This gap is about 120\% of the $0.0204$ benchmark SAM difference with native DDIF (Table~\ref{tab:means}).

\begin{table}[H]
\centering
\caption{Differences in mean SAM/ERGAS between each baseline and DRF (baseline minus DRF).}
\label{tab:means}
\begin{tabular}{lcc}
\toprule
Sensor & DDIF & OTFM\\
\midrule
WV3 & 0.0204/0.0112 & 0.0418/0.0247\\
GF2 & 0.0396/0.0413 & 0.0388/0.0445\\
QB & 0.0237/0.0286 & 0.0641/0.0463\\
\bottomrule
\end{tabular}
\end{table}

\section{Anchor and Schedule Sensitivity}
On each 15-step WV3 posterior-mean trajectory, we compare the predicted residual at each step to the final residual prediction using the relative Euclidean distance. Table~\ref{tab:anchor} averages over steps and scenes. For anchor degradation we blur or horizontally shift the upsampled LRMS, recompute its wavelet condition, and hold PAN and ground truth fixed. Blur and misregistration roughly double the turning angle, yet all paths remain close to straight. Single-step SAM deteriorates substantially in both cases.

\begin{table}[H]
\centering
\caption{WV3 sensitivity to the LRMS anchor. Distances are in high-resolution pixels. Turns and residual drift use 15 steps. SAM uses one.}
\label{tab:anchor}
\setlength{\tabcolsep}{4pt}
\begin{tabular}{lrrr}
\toprule
Anchor & Mean turn & Drift (\%) & SAM\\
\midrule
Original & $0.0189^\circ$ & 0.299 & 2.7184\\
Gaussian blur ($\sigma=2$) & $0.0351^\circ$ & 0.451 & 4.3329\\
Horizontal shift (2 px) & $0.0334^\circ$ & 0.400 & 4.6993\\
\bottomrule
\end{tabular}
\end{table}

At deployment the one-step schedule supplies terminal noise and the local label 0. At $\kappa=1$, passing labels $0,250,499$ to the same noisy input gives SAM $2.7184,2.7294,2.7411$. With label 0, varying only the inference noise scale over $\{0,0.5,1,1.5,2\}$ gives a SAM range of $2.71805$--$2.71933$ (less than $0.05\%$ of the deployed value).

We trained DRF with the cosine schedule and a linear schedule for the cumulative noise parameter $\eta$, using the same endpoints and training seed. Both runs shared initialization, training examples and order, noise draws, optimizer, update budget and one-step inference. Cosine and linear schedules gave SAM/ERGAS $2.8222/2.0630$ and $2.8173/2.0643$, respectively. The linear schedule reduced SAM by $0.17\%$ and increased ERGAS by $0.06\%$.

\section{Native-Resolution Evaluation}
Table~\ref{tab:full} reports no-reference scores on 20 full-resolution scenes per sensor. Lower $D_\lambda$ and $D_s$ indicate less spectral and spatial distortion. Higher QNR indicates a better combined score. On GF2 the one-step model reduces spatial distortion with a small spectral trade-off, and on QB it improves all three means in this comparison.
\begin{table}[H]
\centering
\caption{Full-resolution benchmark means on GF2 and QB. DDIF uses DDIM-25. DRF uses one evaluation.}
\label{tab:full}
\begin{tabular}{llrrr}
\toprule
Sensor & Method & $D_\lambda$ & $D_s$ & QNR\\
\midrule
GF2 & DDIF & 0.0201 & 0.0408 & 0.9398\\
    & DRF  & 0.0230 & 0.0376 & 0.9401\\
QB  & DDIF & 0.0583 & 0.0492 & 0.8954\\
    & DRF  & 0.0324 & 0.0419 & 0.9270\\
\bottomrule
\end{tabular}
\end{table}

\begin{figure*}[ht]
\centering
\includegraphics[width=\textwidth]{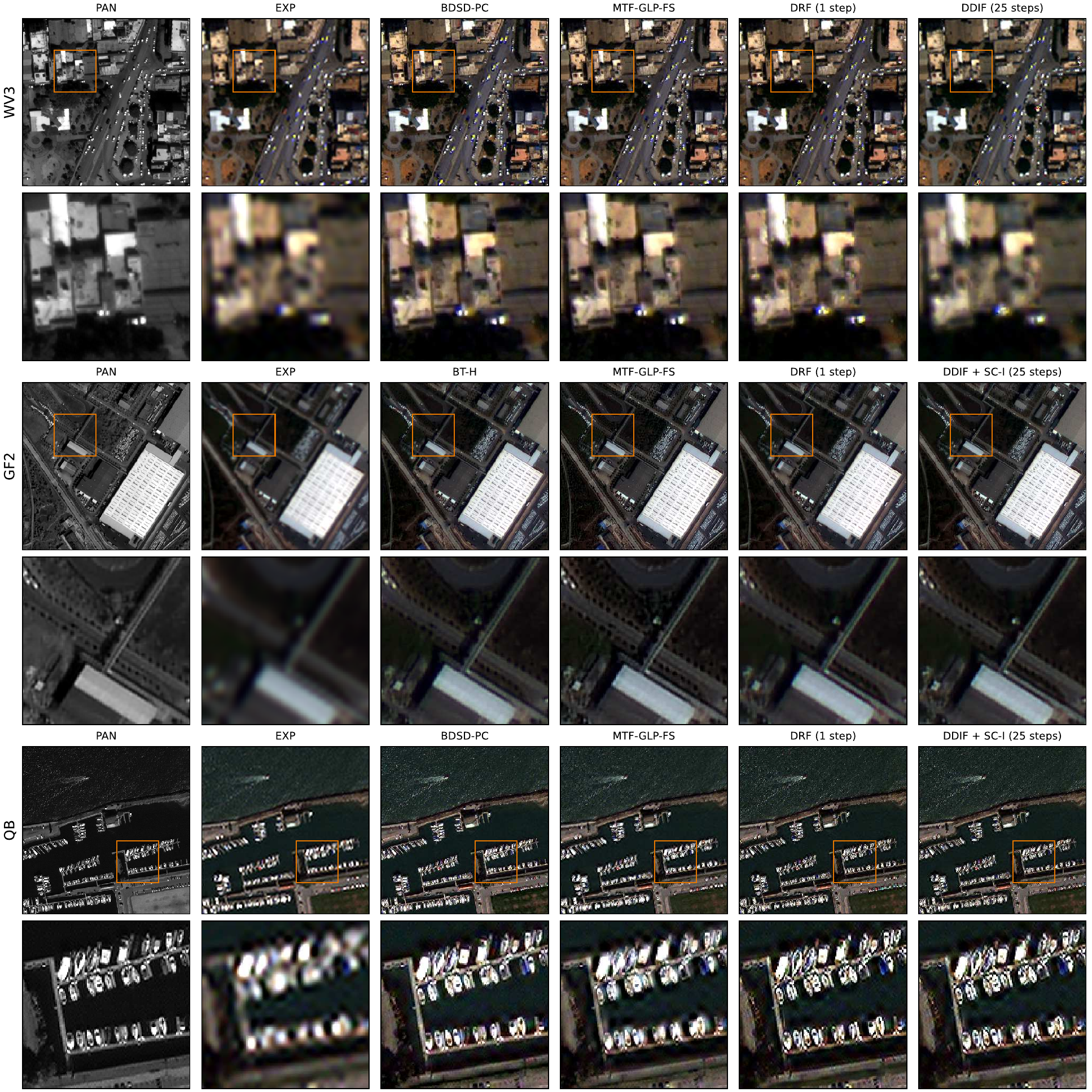}
\caption{Native-resolution scenes and corresponding crops from WV3, GF2 and QB (top to bottom). Each pair of rows shows the first test scene and the outlined region. Within a scene, the multispectral methods share an RGB stretch set by the 1st and 99th percentiles of the upsampled MS image. PAN uses a grayscale stretch.}
\label{fig:native}
\end{figure*}

\textbf{Qualitative comparison.} Full-res are shown in Figure~\ref{fig:native}

\FloatBarrier